\documentclass[11pt]{article}
\usepackage[T1]{fontenc}
\usepackage{times}
\usepackage[margin=1in]{geometry}

\usepackage{amsmath,amsfonts,bm}

\def\eqref#1{equation~\ref{#1}}

\def\1{\bm{1}}

\DeclareMathAlphabet{\mathsfit}{\encodingdefault}{\sfdefault}{m}{sl}
\SetMathAlphabet{\mathsfit}{bold}{\encodingdefault}{\sfdefault}{bx}{n}

\usepackage[hidelinks]{hyperref}
\usepackage{fontawesome5}
\usepackage{url}
\usepackage{booktabs}
\usepackage{graphicx}
\usepackage{float}
\usepackage{amsmath}
\usepackage{amssymb}
\usepackage{pifont}
\usepackage{tikz}
\usepackage{microtype}
\usepackage{xcolor}
\usepackage{colortbl}
\usepackage{multirow}
\usepackage{wrapfig}
\usepackage{subcaption}
\usepackage{etoolbox}
\usepackage{natbib}
\AtEndEnvironment{figure}{\vspace{-4pt}}
\AtEndEnvironment{figure*}{\vspace{-4pt}}
\AtBeginEnvironment{table}{\vspace{-3pt}}
\AtEndEnvironment{table}{\vspace{-4pt}}

\makeatletter
\@ifundefined{keywords}{%
}{}
\makeatother

\definecolor{paperburgundy}{HTML}{6E1A37}
\definecolor{paperrose}{HTML}{AE2448}
\definecolor{paperteal}{HTML}{72BAA9}
\definecolor{papersage}{HTML}{95B56E}
\definecolor{paperslate}{HTML}{5D7A8C}

\newcommand{\cmark}{\textcolor{paperburgundy}{\ding{51}}}
\newcommand{\xmark}{\textcolor{gray!60}{\ding{55}}}
\newsavebox{\pmarkbox}
\savebox{\pmarkbox}{%
  \textcolor{orange!90!black}{%
    \begin{tikzpicture}[baseline=-0.22ex,x=0.30ex,y=0.30ex,line cap=round,line join=round]
      \draw[line width=0.17ex] (0,1.05) -- (0.72,0) -- (1.95,1.5);
      \draw[line width=0.17ex] (0.25,1.25) -- (1.45,0.05);
    \end{tikzpicture}%
  }%
}
\newcommand{\pmark}{\usebox{\pmarkbox}}

\title{T4D: Comprehending the Dynamic World with MLLMs}
\date{}
\author{
\begin{tabular}{c}
Yidan Zhang\textsuperscript{1}\quad
Zeyu Jin\textsuperscript{1}\thanks{These authors contributed equally.}\quad
Ruiyang Wu\textsuperscript{1,*}\quad
Mutian Xu\textsuperscript{1}\\
Anran Lin\textsuperscript{1,2}\quad
Xu Yan\textsuperscript{3}\quad
Dave Zhenyu Chen\textsuperscript{3}\quad
Xiaoguang Han\textsuperscript{1,2}\thanks{Corresponding author: \texttt{hanxiaoguang@cuhk.edu.cn}}\\[0.45em]
{\footnotesize
\textsuperscript{1}SSE, CUHKSZ\quad
\textsuperscript{2}SLAI\quad
\textsuperscript{3}Huawei Noah Research Institute}\\[0.15em]
{\footnotesize
\href{https://github.com/allenyidan/T4D}{\faGithub\ GitHub page}\quad
\href{https://allenyidan.github.io/T4D/}{\faGlobe\ Homepage}}
\end{tabular}
}

\begin{document}
\maketitle

\begin{center}
\vspace{-1.2ex}
\includegraphics[width=\textwidth]{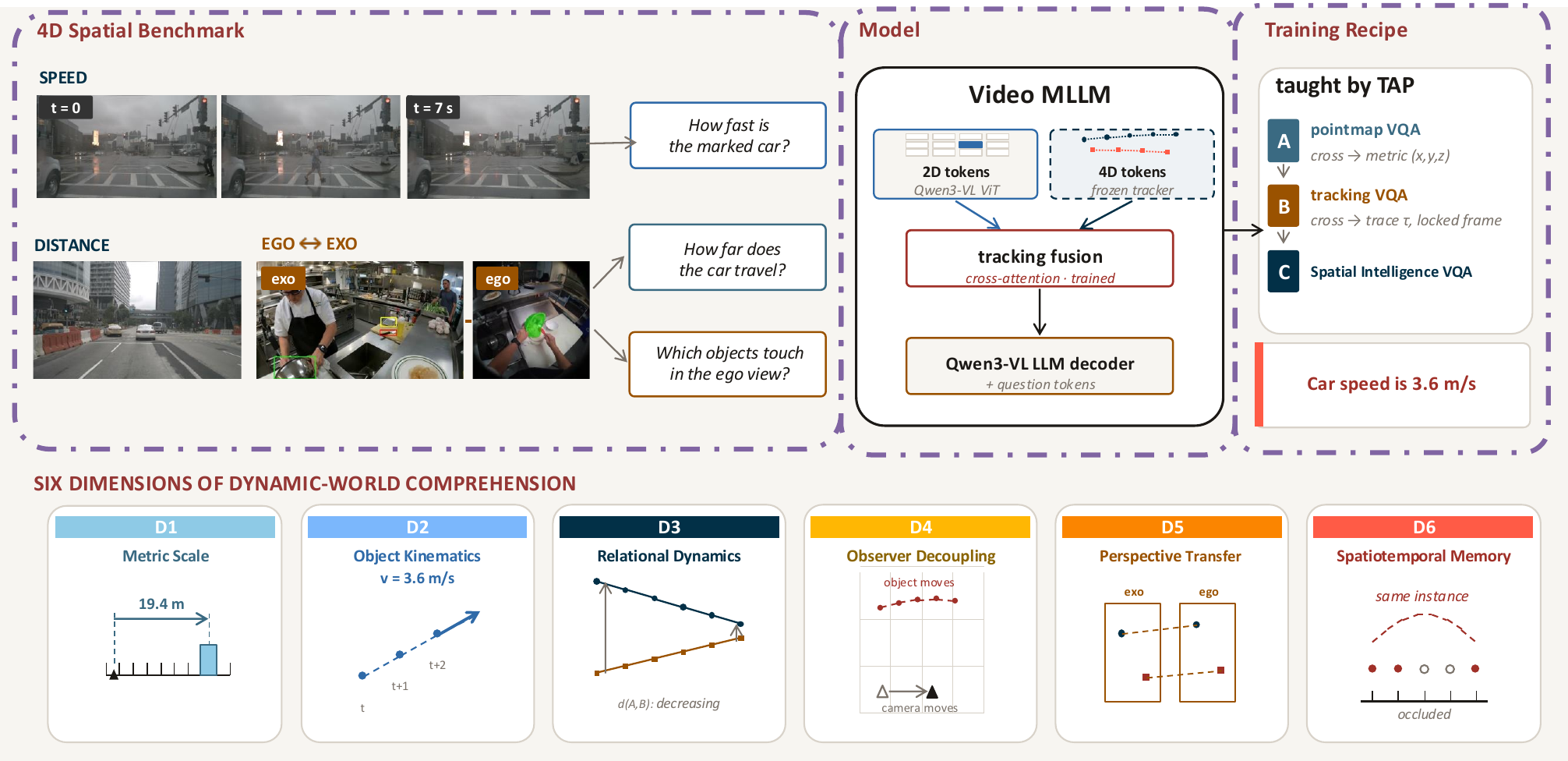}
\captionof{figure}{\textbf{Overview of \textsc{T4D}.}
\emph{4D Spatial Benchmark}: 10 tasks and 3{,}250 expert-verified questions on real indoor and outdoor video, covering all six dimensions.
\emph{Model}: a 4D model is the geometry encoder and supplies 4D trajectories; PAF links each track to appearance through a persistent position address.
\emph{Recipe}: a training recipe aligns 2D visual information with this 4D evidence and closes the shortcut that would bypass the tracks.}
\label{fig:teaser}
\vspace{-1.6ex}
\end{center}

\begin{abstract}
    Multimodal large language models (MLLMs) have made rapid progress on 3D spatial reasoning, yet their understanding of dynamic scenes remains limited.
    Real scenes evolve, and understanding them requires reasoning jointly over space and time---\emph{4D spatial reasoning}.
    Existing benchmarks cover important parts of this problem, but a systematic evaluation of dynamic spatial intelligence, including paired egocentric--allocentric transformation, remains limited.
    We present \textbf{\textsc{T4D}}, a systematic study of dynamic spatial intelligence.
    Building on prior work in spatial intelligence, we organize dynamic spatial reasoning from a temporal perspective.
    This yields six dimensions, instantiated as \textbf{\textsc{T4D-Bench}}: 10 tasks and 3{,}250 expert-verified QA pairs.
    Two difficulties stand in the way of scale: the clips do not share one 4D annotation---outdoor video supplies boxes, tracks, and ego poses, while egocentric video needs another geometric readout---and a language reference is ambiguous among similar objects.
    Our automated pipeline computes each answer from the native measurements and marks the queried entity on the frame, producing the benchmark and about 600K training QA pairs.
    On the algorithm side, \textbf{(1)} we propose the \textsc{T4D} network. It fuses explicit 3D point trajectories of instances with vision, and it attains state-of-the-art on \textsc{T4D-Bench} among MLLMs of comparable scale.
    \textbf{(2)} Trajectory-aligned training (\emph{TAP}), a training recipe, supervises those instance trajectories in a fixed reference frame, aligning 2D vision tokens with the trajectory tokens and improving dynamic metric reasoning.
\end{abstract}

\section{Introduction}
\label{sec:intro}

Recent advances in pre-training and multimodal alignment have enabled multimodal large language models (MLLMs) to achieve remarkable progress on 3D spatial reasoning~\citep{team2024gemini15,bai2025qwen3vl,hong2025glm41v,yang2024thinking}. Much of this progress has focused on static scenes, while real scenes evolve: objects move, observers act, and 3D spatial relations shift continuously. Understanding them demands reasoning jointly over space and time. This capability is fundamental: the physical world is inherently four-dimensional, and applications that must act within it---from embodied AI to VR/AR---all depend on it.

OSI-Bench~\citep{wu2026osibench} provides an important initial exploration of MLLM spatial reasoning in open-world videos, using metric 3D annotations and including kinematic questions. However, it does not provide a unified evaluation across the broader set of dynamic spatial capabilities considered here, particularly paired perspective transfer across egocentric and exocentric videos.

\begin{figure*}[t]
\centering
\begin{subfigure}[t]{0.32\textwidth}
\centering
\includegraphics[width=\linewidth]{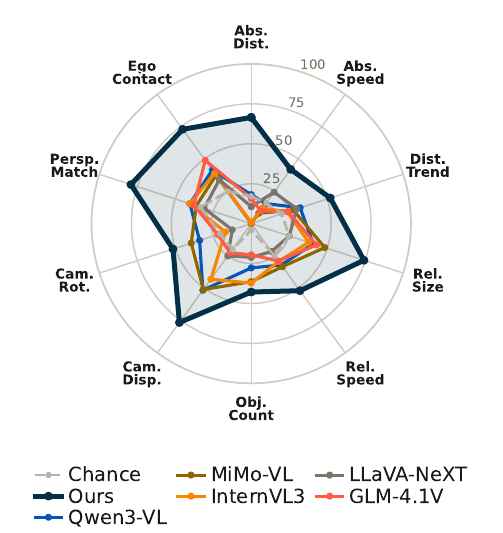}
\caption{Open-source general models.}
\label{fig:radar_official}
\end{subfigure}\hfill
\begin{subfigure}[t]{0.32\textwidth}
\centering
\includegraphics[width=\linewidth]{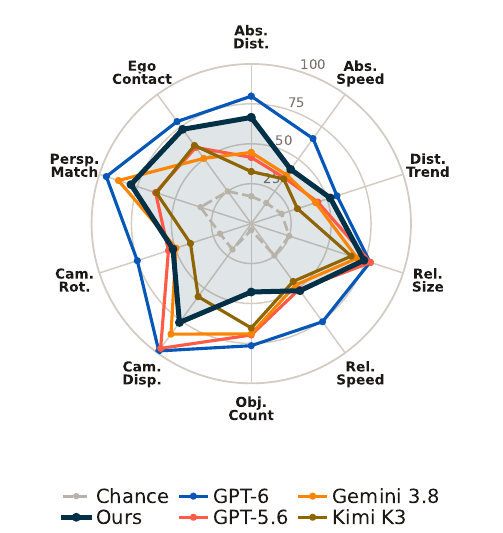}
\caption{Proprietary general models.}
\label{fig:radar_proprietary}
\end{subfigure}\hfill
\begin{subfigure}[t]{0.32\textwidth}
\centering
\includegraphics[width=\linewidth]{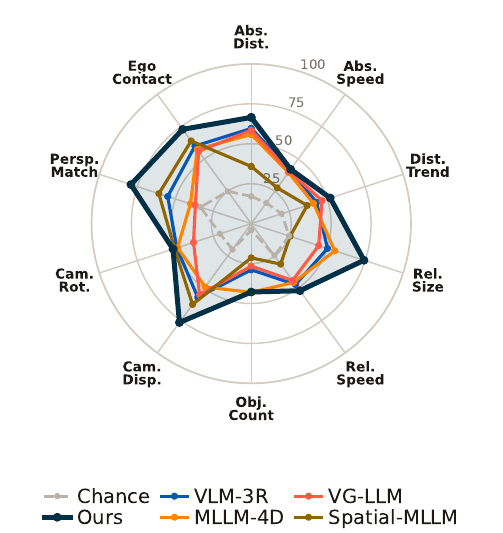}
\caption{Spatial MLLMs.}
\label{fig:radar_spatial}
\end{subfigure}
\caption{\textbf{Performance of different VLMs on \textsc{T4D-Bench}.}}
\vspace{-5pt}
\label{fig:radars}
\end{figure*}

\begin{figure*}[t]
\vspace{-8pt}
\centering
\includegraphics[width=0.72\textwidth]{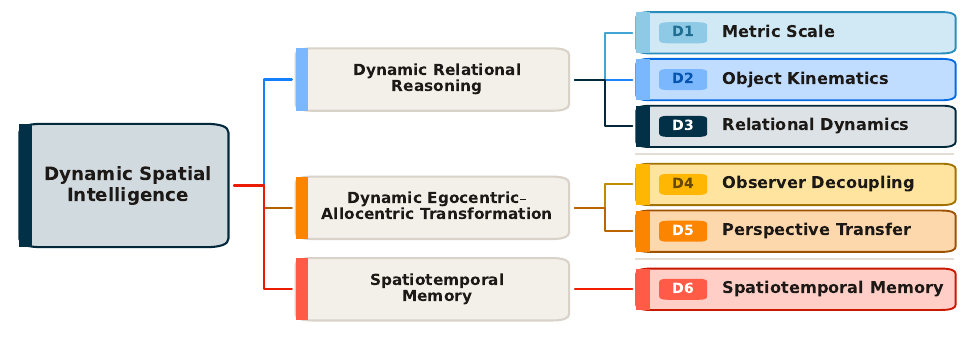}
\vspace{-2pt}
\caption{\textbf{A taxonomy of dynamic spatial intelligence.}
We organize dynamic spatial intelligence into six dimensions (D1--D6), building on prior work in spatial reasoning.}
\vspace{-0.5cm}
\label{fig:taxonomy}
\end{figure*}

Motivated by this gap, we introduce \textsc{T4D} as a systematic study of dynamic spatial intelligence. Building on prior spatial-intelligence taxonomies, we take a top-down approach and organize dynamic spatial reasoning into six dimensions---metric scale, object kinematics, relational dynamics, observer decoupling, perspective transfer, and spatiotemporal memory (Figure~\ref{fig:taxonomy}). This organization guides \textsc{T4D-Bench}, a unified suite with \textbf{10 tasks} and \textbf{3{,}250} QA pairs with numerical and structured answers. Two obstacles stand in the way of building it at scale.
The clips do not share one 4D annotation: outdoor video supplies boxes, tracks, and ego poses, while egocentric video needs another geometric readout, so each answer has to be computed from whichever measurement the footage actually carries.
A language reference is also ambiguous among similar objects, so we place a visual mark on the frame to remove that ambiguity and let the MLLM focus on reasoning about spatial relations.
The same automated pipeline produces \textsc{T4D-Bench} and a filtered training set of about \textbf{600K} QA pairs; every benchmark item is then screened by professional inspectors.

Dynamic metric reasoning needs explicit 3D point trajectories of instances, not only a reconstructed scene field.
Leveraging the capability of existing 4D geometry models, we extract from them sufficient 3D trajectories.
The \textsc{T4D} network fuses them with vision. A track token carries no image position, so a vision query that has grounded an object cannot index that track, and plain cross-attention would treat the tracks as an anonymous bag; position-addressed 4D fusion (\emph{PAF}) assigns each track a persistent image-plane address so the correspondence is available to the match.
Trajectory-aligned training (\emph{TAP}) then supervises the instance trajectory in a fixed reference frame, so the fused tracks are used for the metric answer (Section~\ref{sec:method}).

To sum up, our contributions are:

\noindent\textbf{(1)~\textsc{T4D-Bench}.}
A top-down benchmark design that organizes dynamic spatial reasoning into six dimensions and evaluates them with 10 tasks and 3{,}250 expert-verified QA pairs, including paired-view evaluation across egocentric and exocentric videos.

\smallskip

\noindent\textbf{(2)~Pipeline and large-scale data.}
An automated pipeline over real indoor and outdoor video with native 4D metadata, and the large-scale dataset derived from it: physically checkable VQA comprising \textsc{T4D-Bench} and about 600K training pairs.

\smallskip
\noindent\textbf{(3)~Model.}
We propose the \textsc{T4D} network. It fuses explicit 3D point trajectories of instances with vision, and it attains state-of-the-art on \textsc{T4D-Bench} among MLLMs of comparable scale. We will open-source the model, advancing future work in this field.

\smallskip
\noindent\textbf{(4)~Training recipe.}
Trajectory-aligned training (\emph{TAP}), a training recipe, supervises those instance trajectories in a fixed reference frame, aligning 2D vision tokens with the trajectory tokens and improving dynamic metric reasoning.

\begin{figure}[t]
\centering
\includegraphics[width=\linewidth]{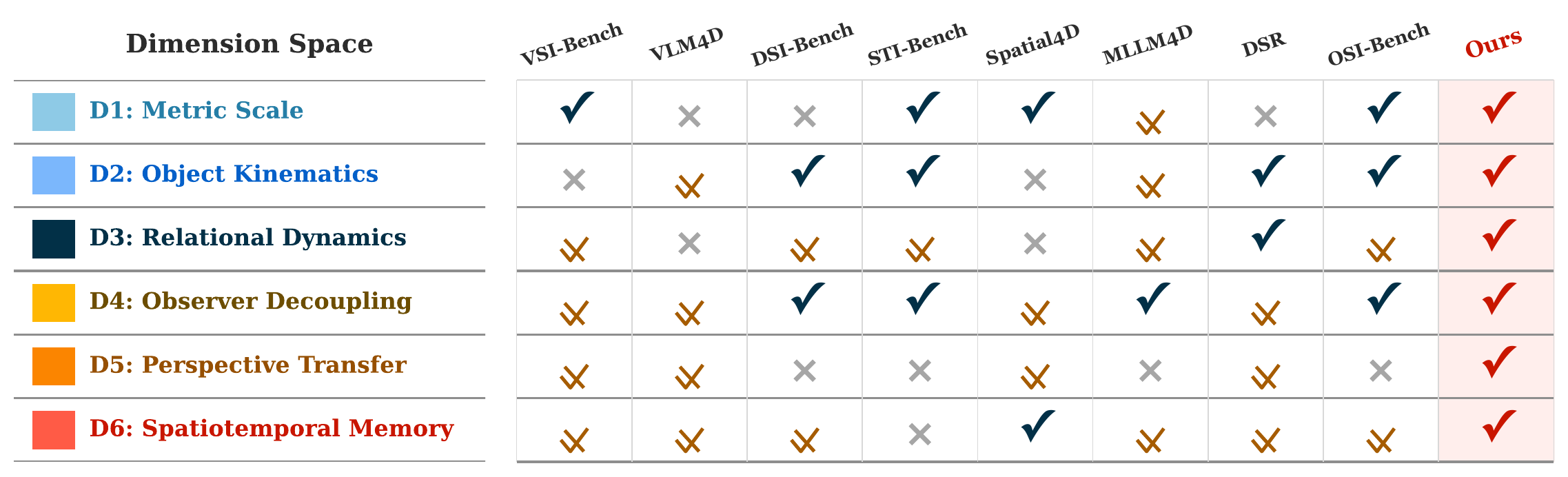}
\caption{\textbf{4D spatial capability matrix}.
\cmark~denotes full support, \pmark~partial support, and \xmark~not evaluated.}
\label{fig:capability_matrix}
\end{figure}

\section{Related Work}
\label{sec:related_work}

\textsc{T4D} sits at the intersection of general-purpose multimodal models, spatial-intelligence evaluation, and geometry-conditioned architectures.
We review each strand in turn, covering both static 3D and dynamic 4D settings.

\subsection{Multimodal Large Language Models}
\label{sec:rw_mllm}

Video MLLMs now dominate open-ended visual instruction following, yet their visual tokens remain 2D appearance features~\citep{liu2023llava,bai2025qwen3vl,yang2024thinking}.
They can name objects and narrate events, and they have begun to support static 3D spatial reasoning, but they are not constructed to report metric distances, world-frame speeds, or correspondences across moving cameras.
\textsc{T4D} therefore keeps a strong video MLLM as the language interface and asks what additional representation---and what evaluation protocol---are required before that interface can perform 4D spatial reasoning.

\subsection{Benchmarks for Spatial Intelligence}
\label{sec:rw_bench}

\paragraph{Static 3D and image-level spatial QA.}
ScanQA~\citep{azuma2022scanqa}, SQA3D~\citep{ma2023sqa3d}, and OpenEQA~\citep{majumdar2024openeqa} test indoor understanding from reconstructions or embodied queries; SpatialVLM~\citep{chen2024spatialvlm}, SpatialRGPT-Bench~\citep{cheng2024spatialrgpt}, and CV-Bench~\citep{tong2024cambrian} probe layout, distance, and size on stills.
VSI-Bench~\citep{yang2024thinking} is the most influential \emph{video} spatial benchmark ($\sim$5{,}000 QA from ScanNet-family egocentric video); MindCube~\citep{yin2025mindcube} stresses perspective taking from sparse views.
These resources established an emerging 3D sense in MLLMs, but remain largely \emph{static}: a snapshot or a slowly explored room is usually enough, and they do not require world-frame object kinematics under a moving observer.

\paragraph{Dynamic 4D and spatiotemporal benchmarks.}
A newer wave targets motion, with each benchmark covering a different slice.
VLM4D~\citep{vlm4d2024} and DSI-Bench~\citep{dsibench2024} ask observer-versus-object questions without open metric answers; STI-Bench~\citep{stibench2024} is the closest quantitative predecessor on camera pose, displacement, and some speed items.
OSI-Bench~\citep{wu2026osibench} evaluates open-world spatial reasoning using pedestrian-perspective videos with metric 3D annotations, including kinematic questions, but does not evaluate paired cross-view transfer of the same spatial fact between egocentric and exocentric videos. \textsc{T4D-Bench} complements it with a top-down organization across six dimensions and this paired-view evaluation.
Spatial4D-Bench~\citep{wang2026spatial4d} scales static metric layout and long-horizon memory; MLLM4D-Bench~\citep{yin2026mllm4d} decomposes object versus camera motion as binned multiple choice.
DSR-Bench~\citep{zhou2026dsr} is the closest contemporaneous suite: in-the-wild video, reconstructed relative-scale geometry, viewpoint transform, and procedural qualitative answers for distance, direction, orientation, and speed---all multiple choice, with no open SI-unit targets.
Figure~\ref{fig:capability_matrix} marks a cell full when a suite has a primary task for that dimension: metric distance in VSI-Bench, STI-Bench, and Spatial4D-Bench; object motion in DSI-Bench and object speed in STI-Bench; distance change and speed comparison in DSR-Bench; observer-versus-object motion in DSI-Bench, STI-Bench, and MLLM4D-Bench; spatial memory in Spatial4D-Bench.
For OSI-Bench, we mark metric scale, object kinematics, and observer decoupling as fully covered; relational dynamics and spatiotemporal memory are partial because its relational tasks are static and its memory demands arise through kinematic tracking, while it does not test paired cross-view transfer.
DSR-Bench's perspective cell stays partial, because its viewpoint changes inside one clip and the questions do not match one fact across an egocentric video and an exocentric video.
Together, these benchmarks cover complementary aspects of dynamic spatial reasoning.

\subsection{Algorithms for Spatial Intelligence}
\label{sec:rw_algo}

One family injects reconstructed geometry into the language model---3D-LLM~\citep{hong20233d}, LLaVA-3D~\citep{zhu2024llava3d}, Spatial-MLLM~\citep{wu2025spatialmllm} (VGGT~\citep{wang2025vggt}), and VLM-3R~\citep{fan2025vlm3r} (CUT3R~\citep{cut3r2024}).
These reconstructors recover scene geometry and camera ego-motion well, and they help static metric questions, but they treat the scene as quasi-static: moving objects are left without persistent, instance-centric trajectories in a declared world frame.
GAP-MLLM~\citep{zhang2026gapmllm} further shows that a reconstruction encoder is unused unless a text loss forces the language head to read it; its pointmap VQA still does not ask for a world-frame trace.
Specialist 4D systems already recover those traces: SpatialTrackerV2~\citep{xiao2025spatialtrackerv2} estimates long-range 3D trajectories and camera pose from ordinary video.
Video MLLMs that ``think in dynamics''---VLM4D~\citep{vlm4d2024}, LAST~\citep{wang2025last}, MLLM-4D~\citep{yin2026mllm4d}---remain early and do not treat instance-centric 4D trajectories as a first-class token stream.

The added representation is therefore not a generic 4D geometry code.
DSR injects a reconstructed relative-scale field; GAP-MLLM activates a geometry stream with static pointmap supervision.
\textsc{T4D} supervises explicit 3D point trajectories of instances in a fixed reference frame, and fuses those trajectories with vision by writing each track's image-plane position into the match.
The gain we claim is on dynamic metric reasoning.

\section{\textsc{T4D} Data}
\label{sec:benchmark}

This section describes how \textsc{T4D} turns real video into data. A single pipeline converts indoor and outdoor clips with native 4D metadata into physically checkable QA pairs, producing \textsc{T4D-Bench}---\textbf{10 tasks} and \textbf{3{,}250} QA pairs, every item screened by professional inspectors---together with a filtered training set of about \textbf{600K} QA pairs. Section~\ref{sec:task_suite} defines the task suite, Section~\ref{sec:data_pipeline} describes the pipeline behind it, and Section~\ref{sec:bench_contrast} reports statistics and positions the benchmark against prior suites.

\subsection{Task Suite}
\label{sec:task_suite}

\textsc{T4D-Bench} is organized around the six dimensions of Figure~\ref{fig:taxonomy}. \emph{Metric scale}, \emph{object kinematics}, and \emph{relational dynamics} (D1--D3) extend relational reasoning to a moving world: they ask for the physical quantities---metric distance and speed, evolving 3D relations---on which embodied agents plan and act, and for which linguistic proxies such as ``near'' or ``fast'' are no substitute. \emph{Observer decoupling} and \emph{perspective transfer} (D4--D5) extend egocentric--allocentric transformation to moving observers: an embodied agent's camera moves with its body, and assistance from a second viewpoint requires the same physical fact to hold across first- and third-person views. \emph{Spatiotemporal memory} (D6) underlies both, keeping instance identity and events aligned across frames and occlusions, as any long-horizon embodied task presumes. Fuller per-dimension definitions are in Appendix~\ref{sec:d1d6}.

\begin{figure*}[t]
\centering
\includegraphics[width=0.98\linewidth]{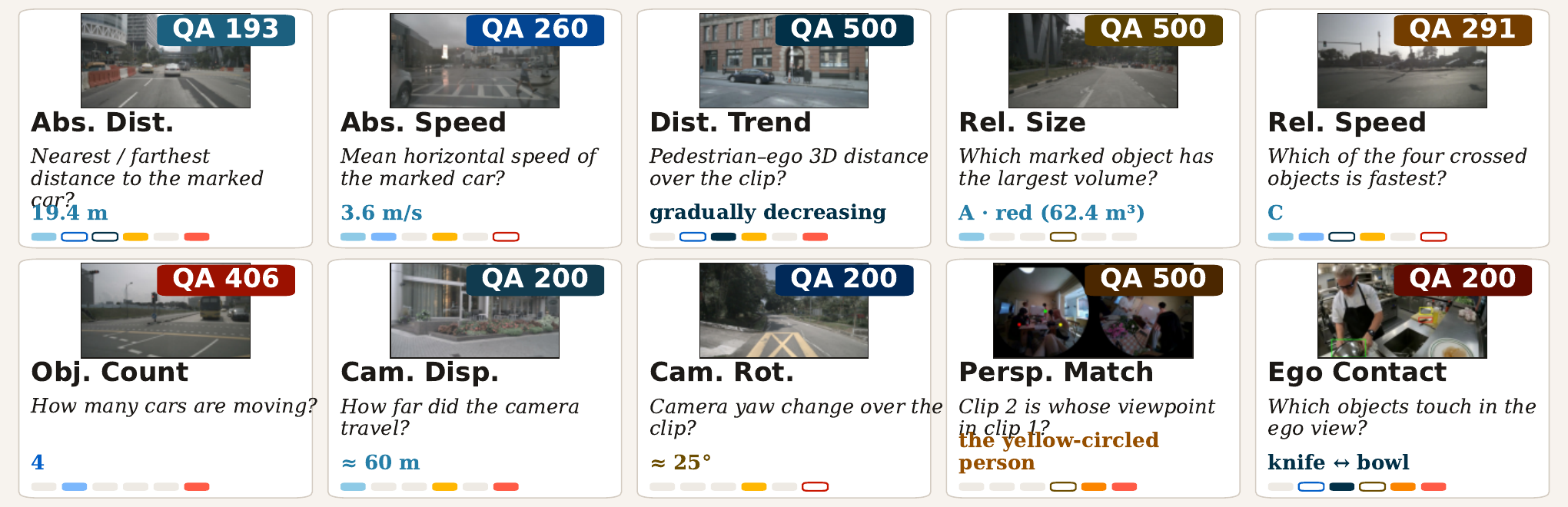}
\caption{\textbf{Examples of the ten \textsc{T4D-Bench} tasks.}
The QA tag is the question count. Chips along the bottom are D1--D6: filled means a primary probe, outlined means also required, empty means not examined.}
\vspace{-0.5cm}
\label{fig:benchmark_overview}
\end{figure*}

 The task--dimension mapping and the question count of each task are on the cards in Figure~\ref{fig:benchmark_overview}.

\subsection{Benchmark Construction}
\label{sec:data_pipeline}

\begin{figure*}[!t]
\centering
\includegraphics[width=0.98\linewidth]{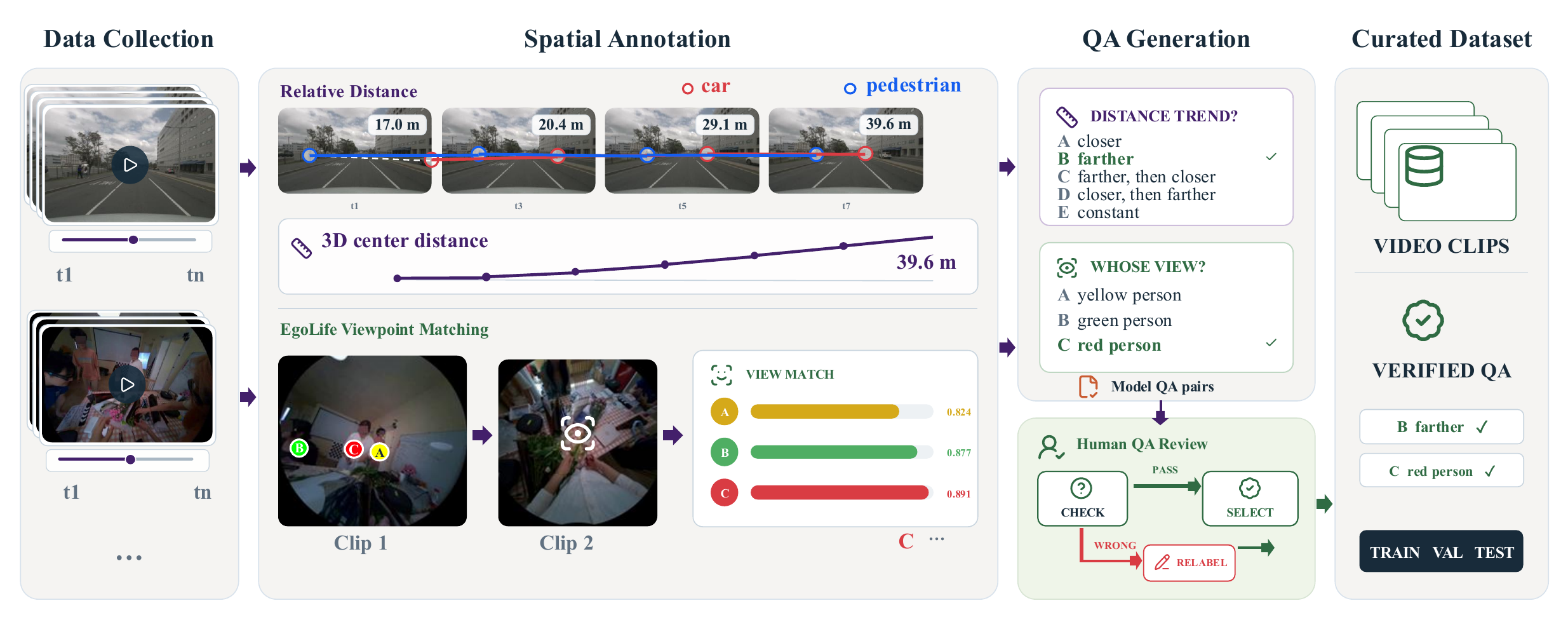}
\caption{\textbf{Data construction pipeline.}
An automated pipeline that scales up training data for dynamic spatial intelligence.}
\label{fig:data_pipeline}
\end{figure*}

All ten tasks come from one pipeline (Figure~\ref{fig:data_pipeline}); only the annotation source and the geometric readout differ. The same stages produce the training questions from footage that already carries metric 4D annotations. Those questions pass the automatic filters and are kept strictly separate and isolated from the benchmark data. The procedure for each task is given in Appendix~\ref{sec:app_task_construction}.

\paragraph{Data filtering.}
A clip is kept only when that task's own criterion is met, so the answer is computed from measurements the footage already carries.
Outdoor clips from nuScenes~\citep{caesar2020nuscenes} supply 3D boxes, tracks, and ego poses, at a keyframe interval of about $0.5\,\mathrm{s}$.
Metric-motion tracks must stay visible for at least four keyframes and must not be near-static; a distance comparison needs a co-visible pair; counting uses instance identities of a named motion state; camera tasks use a 10-frame window with stride 2 and score the summed path, so a loop is not standing still.
Relative size and relative speed concatenate outdoor nuScenes clips into one video: the four marked objects are not taken from a single shot.
\texttt{perspective\_matching} uses EgoLife~\citep{yang2025egolife}, which supplies no boxes: a person is kept only when present for at least 70\% of a five-second window, and exactly three people are retained.
\texttt{egocentric\_contact} keeps a 15-second EgoExo4D window~\citep{grauman2024egoexo4d} with three objects.

\paragraph{Annotation.}
Each source gets its own automated pipeline for extracting annotations, matched to the measurements that source actually carries.
Following \citet{cai2025depthlm,zhang2026gapmllm}, the queried entity is marked on the frame rather than named in the prompt: an adaptive cross on the projected 3D centre, a distinct color when several objects are compared, a colored circle on each person for perspective matching, or three SAM2 boxes on the exocentric view for contact.
Counting draws no mark, because the question covers the full field.
Contact is read from the aligned egocentric view as apparent touch or occlusion, not a 3D collision.
SpatialVID~\citep{wang2025spatialvid} and OmniWorld~\citep{zhou2025omniworld} do not carry metric object tracks, so their pipeline estimates a pseudo-trajectory instead.
That estimate supports an ordering or a trend rather than a metre, and therefore only multiple-choice questions: 35{,}000 relative-speed and 35{,}000 relative-distance items from SpatialVID, and 30{,}000 of each from OmniWorld.
This pool stays out of the official split.

\paragraph{Question-answer pair generation.}
Each procedure computes one checkable answer. Where several wordings are valid, the template varies the queried extreme, the entities, or the bins, while the measurement stays fixed.
Open answers are metres, metres per second, or a count; the remaining tasks are multiple choice, including five distance-trend templates, magnitude or degree bins, and color rankings.
Windows and formulas are in Appendix~\ref{sec:app_task_construction}.

\paragraph{Human-in-the-loop review.}
An automatic filter runs first: several MLLMs each answer the question and assign a confidence score.
Only items with low confidence, or on which the models disagree, are passed to a person.
Benchmark candidates are drawn with a stricter setting of this filter, and every candidate is then reviewed by hand; the items that pass form the official split.
We hired \textbf{12 professional annotators} from a specialist data-annotation company to screen these candidates.
These annotators have extensive experience in data annotation and quality inspection.
The annotators are mixed in gender, age, and background, so that judgements of contact, identity, and marker placement are not left to one person.
They work in a professional data-inspection system (interface in Appendix~\ref{sec:app_human_review}) and follow a strict written protocol.
The review checks three aspects.
\emph{Data quality}: video clarity, the fraction of the frame occupied by the main object, its visibility, and how long it remains in view.
\emph{Answer quality}: whether the speed, size, pose, and spatial relations stated in the answer agree with the video and with physical common sense.
\emph{QA-template quality}: whether the generated question and answer are fluent and unambiguous.

\subsection{Benchmark Statistics}
\label{sec:bench_contrast}

The official split contains 2{,}944 clips and 3{,}250 questions (Table~\ref{tab:bench_stats}): 2{,}298 outdoor clips (2{,}604 questions) and 646 indoor clips (646 questions), as in Figure~\ref{fig:bench_profile}a. Outdoor questions outnumber outdoor clips because object counting asks several questions of one clip. Clips last $1.4$--$72\,\mathrm{s}$ (mean $15.8\,\mathrm{s}$), and evaluation keeps at most 128 frames (Figure~\ref{fig:bench_stats}). Of the 3{,}250 answers, 859 are open numbers---metres, metres per second, or counts---and the remaining 2{,}391 are multiple choice. Per-task share and question wording are in Figure~\ref{fig:bench_profile}.

\section{Framework}
\label{sec:method}

This section introduces the \textsc{T4D} network and the training recipe TAP.
Section~\ref{sec:method_arch} specifies the network, Section~\ref{sec:method_fuse} the position-addressed fusion of tracks with vision (PAF), and Section~\ref{sec:method_tap} the trajectory-aligned training recipe (TAP).

\begin{figure*}[t]
\centering
\includegraphics[width=0.98\linewidth]{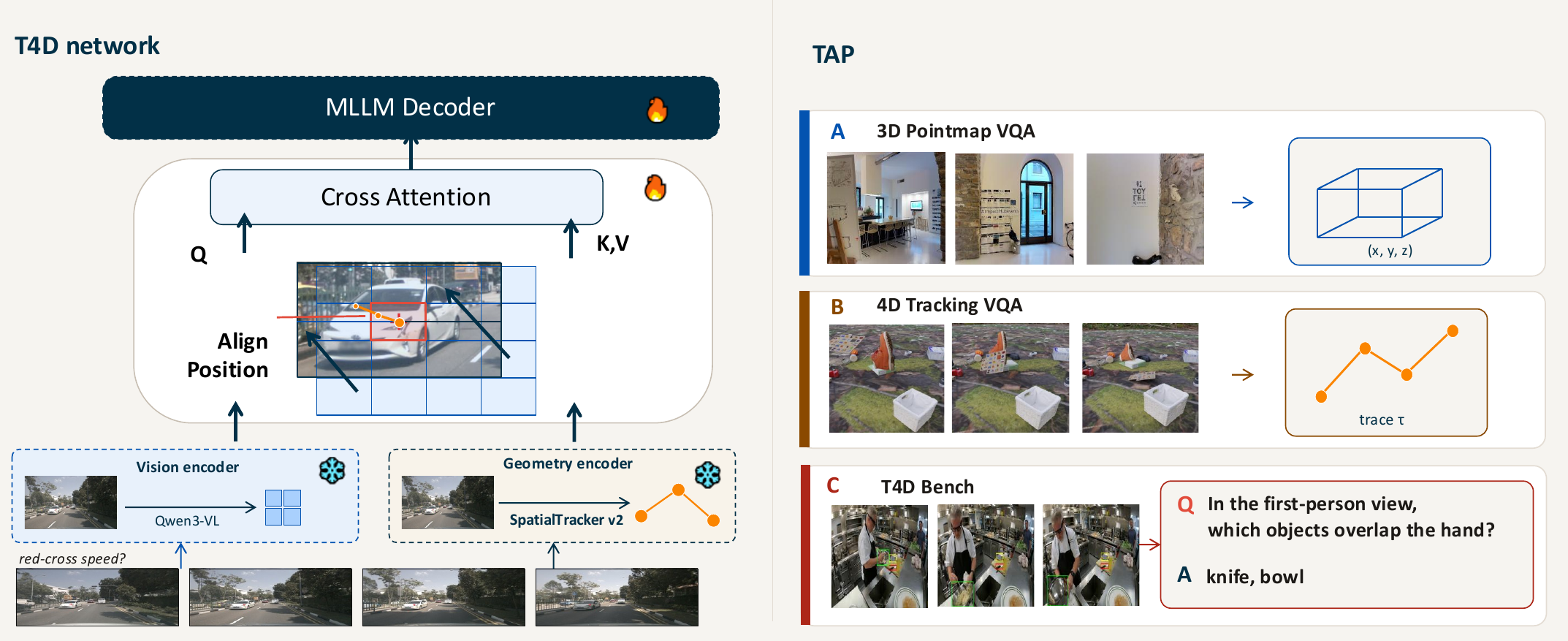}
\caption{\textbf{The \textsc{T4D} network and TAP.}
A frozen vision encoder and a frozen 4D tracker are fused on the image plane, and the language model reads the result. TAP aligns this model to pointmaps, tracks, and spatial questions.}
\label{fig:framework}
\end{figure*}

\subsection{Model Architecture}
\label{sec:method_arch}

The \textsc{T4D} network uses a frozen SpatialTrackerV2 as its 3D trajectory expert and Qwen3-VL as the video backbone, with a small trainable fusion stack between them (Figure~\ref{fig:framework}).
On the appearance side, we take the vision tokens of Qwen3-VL \emph{before} its multimodal merger, $V \in \mathbb{R}^{T \times H \times W \times d}$; the merger and the language decoder sit after fusion.
On the geometry side, SpatialTrackerV2 is used off the shelf and kept frozen: we run it once per clip and cache its per-frame sync tokens, each the concatenation of a 2D and a 3D feature, $G_{\mathrm{raw}}\in\mathbb{R}^{T\times L\times 768}$.
A learned projection $\mathrm{token\_proj}:\mathbb{R}^{768}\!\to\!\mathbb{R}^{d}$ maps them to the vision width ($d{=}1024$ on the 4B backbone), giving $G\in\mathbb{R}^{T\times L\times d}$. The bank is the image-plane grid of tracking queries $\mathcal{Q}$ (as in SpatialTrackerV2), followed by the visual-odometry (VO) support tracks used for camera motion, which are not bound to that grid.
How these two streams are matched and written back is the subject of Section~\ref{sec:method_fuse}.
Only the projection, the fusion block, and a LoRA adapter on the LLM ($r{=}64$, $\alpha{=}128$) receive gradients, so the 4D evidence available to the model is fixed by the tracker rather than relearned.

\subsection{Position-Addressed 4D Fusion}
\label{sec:method_fuse}

A vision token carries its image position; a track token does not, so a query that has grounded the object still cannot index that track, and plain cross-attention matches the two only by content.
PAF assigns each track a persistent address---its initial query-grid coordinate---that identifies the track across frames.
This fixed address serves only as a persistent track identifier, while the per-frame motion information is carried by the corresponding sync-token content.
\begin{equation}
  \mathrm{PE}_\ell =
  \begin{cases}
    \mathrm{MLP}(u_\ell, v_\ell), & \ell \in \mathcal{Q},\\[2pt]
    e^{\mathrm{vo}} + E^{\mathrm{idx}}_{\ell}, & \ell \in \mathrm{VO},
  \end{cases}
  \qquad
  \hat{G} = G + \mathrm{PE},
\end{equation}
where $(u_\ell,v_\ell)$ are the normalized image coordinates of grid query $\ell\in\mathcal{Q}$.
A VO support track is not bound to the query grid $\mathcal{Q}$---SpatialTrackerV2 samples these points to stabilize camera motion rather than to mark a fixed image location---so it receives a learned type vector $e^{\mathrm{vo}}$ and an index embedding $E^{\mathrm{idx}}$, and enters the match as global motion context rather than as co-located local evidence.
Vision tokens then attend to this position-tagged bank (Figure~\ref{fig:framework}),
\begin{equation}
  \tilde{V} = V + \mathrm{MHA}\bigl(\mathrm{LN}(V),\, \mathrm{LN}(\hat{G}),\, \mathrm{LN}(\hat{G})\bigr),
  \label{eq:paf}
\end{equation}
with appearance as queries and tracks as keys and values.
The residual writes the retrieved geometry back onto the vision tokens, so the language model keeps reading the appearance stream with the attended traces mixed in.
Two Transformer blocks then mix the fused grid, and Qwen3-VL's spatial merger lifts it into the LLM width.

\subsection{Trajectory-Aligned Training}
\label{sec:method_tap}

Even with PAF, the residual path can still answer from appearance and leave the tracks unread.
GAP-MLLM~\citep{zhang2026gapmllm} closes this shortcut on static scenes with a visual cross and pointmap VQA.
In dynamic scenes, however, pointmap VQA does not align the vision tokens with the trajectory tokens: the language head can still produce the metric answer from 2D appearance alone.
TAP therefore adds trajectory supervision on top of that recipe (Figure~\ref{fig:framework}).
The stage-to-axis map is in Table~\ref{tab:tap_d1d6}.

\begin{table}[!t]
\centering
\caption{\textbf{Test results on \textsc{T4D-Bench}} (\%).
Open-weight and proprietary general models are zero-shot.
Qwen3-VL-4B and the specialist spatial models are finetuned on the same data as \textsc{T4D}.
\textbf{Bold} marks the highest score within each block.
$\triangle$~means the parameter count is not publicly disclosed.}
\label{tab:main_results}
\scriptsize
\setlength{\tabcolsep}{2.2pt}
\scalebox{0.9}{%
\begin{tabular}{lcccccccccccc}
\toprule
Model & Params & \shortstack{Abs.\\Dist.} & \shortstack{Abs.\\Speed} & \shortstack{Dist.\\Trend} & \shortstack{Rel.\\Size} & \shortstack{Rel.\\Speed} & \shortstack{Obj.\\Count} & \shortstack{Cam.\\Disp.} & \shortstack{Cam.\\Rot.} & \shortstack{Persp.\\Match} & \shortstack{Ego\\Contact} & Overall \\
\midrule
\textit{Chance} & -- & 17.1 & 16.0 & 20.0 & 25.0 & 24.7 & 4.0 & 20.0 & 20.5 & 33.4 & 25.0 & 20.6 \\
\midrule
\multicolumn{13}{l}{\textit{Zero-shot open models (official split)}} \\
Qwen3-VL~\citep{bai2025qwen3vl} & 8B & \textbf{18.1} & 15.5 & \textbf{32.2} & 40.8 & 32.0 & 27.7 & \textbf{51.5} & 34.0 & \textbf{40.4} & 41.5 & \textbf{33.4} \\
MiMo-VL~\citep{xiaomi2025mimovl} & 7B & 0.3 & 8.0 & 27.6 & \textbf{48.4} & \textbf{33.3} & 36.3 & 51.0 & \textbf{39.5} & 36.2 & 37.5 & 31.8 \\
InternVL3~\citep{chen2024internvl} & 8B & 0.9 & 12.1 & 23.8 & 37.8 & 29.2 & \textbf{37.2} & 43.0 & 17.0 & \textbf{40.4} & 39.0 & 28.0 \\
LLaVA-NeXT~\citep{zhang2024llavanext} & 7B & 10.7 & \textbf{24.3} & 30.0 & 25.0 & 21.6 & 21.1 & 25.0 & 12.5 & 31.0 & 34.0 & 23.5 \\
GLM-4.1V-Thinking~\citep{hong2025glm41v} & 9B & 15.8 & 9.9 & 24.2 & 43.0 & 28.9 & 19.5 & 22.5 & 22.0 & 37.8 & \textbf{49.0} & 27.3 \\
\midrule
\multicolumn{13}{l}{\textit{Zero-shot proprietary models}} \\
GPT-6 Astra & $\triangle$ & \textbf{79.8} & \textbf{65.8} & \textbf{56.4} & 78.2 & \textbf{75.9} & \textbf{76.4} & \textbf{98.5} & \textbf{75.0} & \textbf{95.4} & \textbf{79.0} & \textbf{78.0} \\
GPT-5.6 Sol & $\triangle$ & 41.5 & 35.4 & 43.8 & \textbf{78.6} & 50.9 & 69.7 & 96.5 & 54.5 & 63.0 & 59.0 & 59.3 \\
Gemini 3.8 Flash & $\triangle$ & 44.6 & 37.7 & 42.4 & 69.8 & 47.4 & 69.0 & 85.5 & 49.5 & 87.4 & 50.5 & 58.4 \\
Kimi K3 & 2800B & 32.6 & 34.6 & 30.4 & 65.8 & 44.7 & 65.3 & 56.5 & 40.0 & 62.4 & 60.5 & 49.3 \\
\midrule
\multicolumn{13}{l}{\textit{Finetuned on the same data as T4D}} \\
Qwen3-VL-4B~\citep{bai2025qwen3vl} & 4B & 49.1 & 28.9 & 42.4 & \textbf{58.4} & 38.8 & 40.1 & 58.5 & 47.0 & 37.0 & \textbf{65.0} & 46.5 \\
VLM-3R~\citep{fan2025vlm3r} & 7B & \textbf{59.6} & \textbf{41.6} & 43.0 & 50.2 & \textbf{47.1} & 28.9 & 57.0 & 49.0 & 55.0 & 60.0 & \textbf{49.1} \\
MLLM-4D~\citep{yin2026mllm4d} & 7B & 55.8 & 39.6 & 41.0 & 55.0 & 45.4 & \textbf{43.0} & 49.0 & 48.5 & 40.0 & 57.5 & 47.5 \\
VG-LLM~\citep{zheng2025vgllm} & 8B & 58.5 & 40.5 & \textbf{46.6} & 44.4 & 44.0 & 26.6 & 55.0 & 38.0 & 36.8 & 56.0 & 44.6 \\
Spatial-MLLM~\citep{wu2025spatialmllm} & 3B & 35.8 & 27.7 & 36.8 & 25.6 & 31.3 & 21.4 & \textbf{62.5} & \textbf{50.5} & \textbf{60.8} & 64.0 & 41.6 \\
\midrule
\textbf{Ours (T4D)} & 4B & \textbf{66.5} & \textbf{42.0} & \textbf{52.0} & \textbf{74.2} & \textbf{51.9} & 42.8 & \textbf{76.5} & \textbf{51.5} & \textbf{79.2} & \textbf{73.0} & \textbf{61.0} \\
\bottomrule
\end{tabular}}
\vspace{-2ex}
\end{table}

\textbf{Stage~A} is only a scale warm-up: $10$k pointmap QA pairs from 3RScan~\citep{wald2019rio}, ARKitScenes~\citep{baruch2021arkitscenes}, and Matterport3D~\citep{chang2017matterport3d}, with a GAP-style metric $(x,y,z)$ in a locked first-frame camera, so fusion must use SpatialTrackerV2's metric structure rather than 2D scale heuristics.
\textbf{Stage~B} trains 4D tracking on $15$k trajectory QA pairs from PointOdyssey~\citep{zheng2023pointodyssey}, nuScenes~\citep{caesar2020nuscenes}, Kubric~\citep{greff2022kubric}, Waymo~\citep{sun2020waymo}, and Dynamic Replica~\citep{karaev2023dynamicstereo}.
It uses the same cross as an instance query: on a $T$-frame clip we sample a mark index $K$, draw the cross only on frame $K$, lock a right--down--forward camera at $K$, and ask for the marked object's 3D centre from $K$ through $T{-}1$,$\tau = \bigl[(x_K,y_K,z_K),\ldots,(x_{T-1},y_{T-1},z_{T-1})\bigr]$

optionally prefixed by a short object name.
Emitting $\tau$ binds the cross to an appearance identity, reads a metric track rather than image-plane flow, and holds the declared frame while the ego camera moves.
The \textbf{Stage~B} data pipeline is deferred to Appendix~\ref{sec:app_tracking_vqa} (Figure~\ref{fig:tracking_vqa_pipeline}) for space.
The nuScenes and Waymo clips used to build this set are completely disjoint from \textsc{T4D-Bench}.
\textbf{Stage~C} finetunes on the spatial tasks of Section~\ref{sec:task_suite} without changing the architecture: the head that learned to speak traces is asked for the derived quantities those traces determine.
Motivated by the mismatch test of 3D-RDQA~\citep{li20253drdqa}, \emph{TrajDQA} randomly replaces the 4D features of a clip with those of another video while leaving the RGB unchanged.
The model is then asked to output the text \texttt{INCONSISTENT} rather than the ground-truth trajectory $\tau$, so the language head must read the supplied 4D features and cannot produce the answer from 2D appearance alone.

\vspace{-0.5cm}
\section{Experiments and Analysis}
\label{sec:experiments}

\subsection{Setup}
\label{sec:exp_setup}

We evaluate the official ten-task split of \textsc{T4D-Bench}. Multiple-choice tasks use exact-match accuracy; numeric tasks (\texttt{absolute\_distance}, \texttt{absolute\_speed}, and \texttt{object\_counting}) use mean relative accuracy (MRA). Given prediction $\hat{y}$, ground truth $y$, and threshold $\theta$, an answer is correct when $|\hat{y}-y|/|y|\le 1-\theta$. MRA averages this indicator over $\mathcal{C}=\{0.5,0.55,\ldots,0.95\}$, corresponding to relative-error tolerances from $50\%$ to $5\%$; when $y{=}0$, only $\hat{y}{=}0$ is correct. Each task score is the mean per-question MRA (percent), and Overall is the mean of the ten task scores. \textit{Chance} is a video-blind baseline.

All models in Table~\ref{tab:main_results} use the same resolution: aspect-ratio-preserving resize to a $512$-pixel long side and at most $128$ frames per clip.

The T4D network uses Qwen3-VL-4B as the video backbone and frozen SpatialTrackerV2 as the trajectory expert, joined by PAF (Section~\ref{sec:method}).
The grid size is $6$ and the VO size is $189$.
Only $\mathrm{token\_proj}$, the fusion block, and a LoRA adapter on the LLM ($r{=}64$, $\alpha{=}128$) are trained.

We use AdamW with a cosine schedule and $3\%$ warmup on $16$ GPUs (ZeRO-2).
Alignment stages use a peak learning rate of $5{\times}10^{-6}$; Final finetune stage(Stage C) uses a peak learning rate of $1{\times}10^{-5}$.

\subsection{Result}
\label{sec:exp_main}

Our $4$B model reaches Overall $61.0$, against $46.5$ for the same-data Qwen3-VL-4B backbone without a trajectory expert (Table~\ref{tab:main_results}).
It trails GPT-6 Astra ($78.0$), yet surpasses every other proprietary or open-weight general model in the table---GPT-5.6 Sol ($59.3$), Gemini 3.8 Flash ($58.4$), Kimi K3 ($49.3$), and the best open model ($33.4$)---despite a far smaller parameter count.
The specialists trained on the same data remain behind as well (best $49.1$).

The gap is not uniform across tasks.
Specialists nearly match us on absolute speed ($41.6$ against $42.0$) and camera rotation ($50.5$ against $51.5$).
The largest lead is on perspective matching ($79.2$ against $60.8$).
Counting is the one column a same-data specialist leads (MLLM-4D, $43.0$ against $42.8$).
On the external VSI-Bench, \textsc{T4D} obtains an Avg. of $69.38\%$, exceeding VLM-3R ($60.9\%$) and VG-LLM ($47.3\%$); see Appendix~\ref{sec:app_vsi}, Table~\ref{tab:vsi}.

\begin{figure}[t]
\centering
\includegraphics[width=0.85\linewidth]{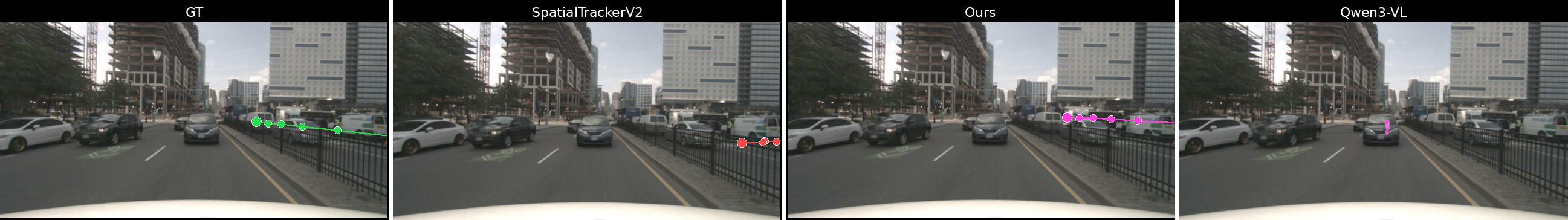}
\caption{\textbf{Trajectory predictions on the same test examples.}
From left to right: ground truth, SpatialTrackerV2 queried at the marked point, \textsc{T4D}, and Qwen3-VL-4B. Qwen3-VL-4B's predictions often collapse to a point near the image center.}
\vspace{-3ex}
\label{fig:trace_compare}
\end{figure}

\subsection{Ablation}
\label{sec:exp_ablation}

Against this backbone, the largest gain is perspective matching ($37.0$ to $79.2$).
Dropping Stage~A hurts scene-scale comparisons, most clearly relative size ($74.2$ to $65.4$); dropping Stage~B hurts the marked-instance questions: absolute distance, absolute speed, and distance trend ($52.0$ to $50.4$).
Dropping TrajDQA lowers absolute distance ($66.5$ to $61.7$) and absolute speed ($42.0$ to $41.5$).
Ablating PAF with full TAP reduces Overall by $2.3$ points ($61.0$ to $58.7$), mostly on perspective matching ($79.2$ to $71.6$) and egocentric contact ($73.0$ to $68.5$).

\begin{table}[!t]
\centering
\caption{\textbf{Ablations on \textsc{T4D-Bench}} (\%).}
\vspace{-1ex}
\label{tab:ablation}
\scriptsize
\setlength{\tabcolsep}{2.2pt}
\setlength{\aboverulesep}{0.35ex}
\setlength{\belowrulesep}{0.45ex}
\renewcommand{\arraystretch}{0.94}
\begin{tabular}{lccccccccccc}
\toprule
Variant & \shortstack{Abs.\\Dist.} & \shortstack{Abs.\\Speed} & \shortstack{Dist.\\Trend} & \shortstack{Rel.\\Size} & \shortstack{Rel.\\Speed} & \shortstack{Obj.\\Count} & \shortstack{Cam.\\Disp.} & \shortstack{Cam.\\Rot.} & \shortstack{Persp.\\Match} & \shortstack{Ego\\Contact} & Overall \\
\midrule
\multicolumn{12}{l}{\textit{Backbone, same data}} \\
Qwen3-VL-4B & 49.1 & 28.9 & 42.4 & 58.4 & 38.8 & 40.1 & 58.5 & 47.0 & 37.0 & 65.0 & 46.5 \\
\midrule
\multicolumn{12}{l}{\textit{Training recipe}} \\
w/o Stage~A & 61.7 & 38.5 & \textbf{52.2} & 65.4 & \textbf{55.3} & 41.5 & 73.0 & 44.0 & 72.8 & 66.0 & 57.0 \\
w/o Stage~B & 59.1 & 26.9 & 50.4 & 70.2 & 47.8 & 42.6 & 74.5 & 41.0 & 76.2 & 64.5 & 55.3 \\
w/o Stage~A/B & 44.6 & 29.2 & 47.4 & 62.4 & 49.8 & 43.8 & 72.0 & 37.5 & 77.4 & 60.5 & 52.5 \\
w/o TrajDQA & 61.7 & 41.5 & 48.2 & 72.6 & 54.0 & 40.5 & 72.5 & 46.0 & 63.8 & \textbf{73.0} & 57.4 \\
\midrule
\multicolumn{12}{l}{\textit{Fusion, on full TAP}} \\
w/o PAF & 62.2 & 39.2 & 51.4 & 73.4 & 51.2 & \textbf{44.9} & 75.0 & 49.5 & 71.6 & 68.5 & 58.7 \\
\textbf{Ours (T4D)} & \textbf{66.5} & \textbf{42.0} & 52.0 & \textbf{74.2} & 51.9 & 42.8 & \textbf{76.5} & \textbf{51.5} & \textbf{79.2} & \textbf{73.0} & \textbf{61.0} \\
\bottomrule
\end{tabular}
\vspace{-2ex}
\end{table}

\newpage
On the same test set, \textsc{T4D}'s generated trajectories achieve a mean ADE of $10.45$\,m, versus $8.36$\,m for SpatialTrackerV2 and $29.73$\,m for Qwen3-VL-4B, whose tracks often collapse to a point near the image center (Figure~\ref{fig:trace_compare}). This shows the benefit of the trajectory expert and the learned alignment; it does not imply that the language model recovers the expert's full trajectory accuracy.

\vspace{-0.45cm}
\section{Conclusion}
\label{sec:conclusion}

\textsc{T4D} studies dynamic spatial intelligence through \textsc{T4D-Bench}, a six-dimensional evaluation with 10 tasks and 3{,}250 expert-verified QA pairs, and a pipeline yielding about 600K training pairs. The \textsc{T4D} network fuses explicit 3D point trajectories with vision and, with trajectory-aligned training (\emph{TAP}), leads \textsc{T4D-Bench} among comparable-scale MLLMs.

\textbf{Limitation.}
The state-of-the-art claim is limited to comparable-scale MLLMs; GPT-6 Astra still leads on every task. The perspective tasks use only EgoLife and EgoExo4D and would benefit from broader data.

\bibliography{references}
\bibliographystyle{plainnat}

\newpage
\appendix
\section{Appendix}
\label{sec:appendix}

\subsection{Six evaluation dimensions}
\label{sec:d1d6}

The six dimensions in Figure~\ref{fig:taxonomy} are the scoring space of Section~\ref{sec:task_suite}.
A task is a \emph{primary probe} of a dimension when answering it requires that capability as a necessary condition; a task may probe several dimensions at once.

\paragraph{D1: Metric Scale.}
Does the answer live in a real physical unit and remain testable against 3D annotations?
The probes are open numerical distance and speed ($\mathrm{m}$, $\mathrm{m/s}$), volume comparison ($\mathrm{m}^3$), and metric camera displacement.

\paragraph{D2: Object Kinematics.}
Can the model tell whether objects move, how fast they move, and which of several movers is faster, in the world frame?
This uses multi-frame tracking and velocity, not image-plane optical flow.
The probes are absolute speed, relative-speed ranking, and dynamic object counting.

\paragraph{D3: Relational Dynamics.}
How does the 3D relation between two entities change over time---approaching, receding, or remaining roughly constant---including contact read from another viewpoint?
The probes are inter-object distance trends and egocentric contact.

\paragraph{D4: Observer Decoupling.}
When the camera itself is moving, can the model still answer in the declared frame (world or ego-vehicle) instead of reading pixel motion as object motion?
The probes are world-frame object questions under ego-motion, plus explicit camera displacement and camera rotation.
Outdoor questions recorded from a moving camera are answered in the world frame, so this dimension is also required when the question does not mention the camera.

\paragraph{D5: Perspective Transfer.}
Can the model match the same scene across viewpoints---first-person against third-person, or two temporally aligned clips?
The probes test matching a scene across viewpoints and transferring remembered egocentric contact across views.

\paragraph{D6: Spatiotemporal Memory.}
Can the model keep instance identity, attributes, and events aligned across frames, including occlusions, reappearances, and temporal extrema (nearest / farthest)?
The probes are counting, distance extrema, relational trends, camera-motion aggregation, and cross-view memory.
\texttt{egocentric\_contact} combines relational dynamics, perspective transfer, and memory: the contact must be remembered and transferred across views.

\begin{table}[h]
\centering
\caption{\textbf{TAP versus the measurement space.}
Each stage is a necessary condition for a subset of D1--D6; none is a full substitute for \textsc{T4D-Bench}.}
\label{tab:tap_d1d6}
\small
\begin{tabular}{lll}
\toprule
Stage & Native 4D target & Primary axes activated \\
\midrule
\textbf{A}: pointmap VQA & prompted $(x,y,z)$ in a locked camera & D1 \\
\textbf{B}: tracking VQA & prompted trace $\tau$ in the mark-frame camera & D1, D2, D4, D6 \\
\textbf{C}: \textsc{T4D-Bench} & metres, $\mathrm{m/s}$, pair trends, ego--exo & D1--D6 \\
\bottomrule
\end{tabular}
\end{table}

\subsection{Per-task construction}
\label{sec:app_task_construction}

This section instantiates the pipeline of Section~\ref{sec:data_pipeline} for each official task.
The eight outdoor tasks use 3D boxes, instance tracks, and ego poses from nuScenes~\citep{caesar2020nuscenes}.
Unless noted, consecutive keyframes are about $0.5\,\mathrm{s}$ apart, queried entities are marked with a spatial cross on visible frames, and evaluation samples at most 128 frames.

\paragraph{\texttt{absolute\_distance} (open, $\mathrm{m}$).}
We sample a tracked object that remains visible over a contiguous span and mark it from its first visible frame.
The answer is the nearest or farthest 3D centre distance from the ego-vehicle reference point to the object centre, over that first-to-last visible span, in the mark-frame camera ($x$ right, $y$ down, $z$ forward).
Clips with a broken track or a missing ego pose are dropped.

\paragraph{\texttt{absolute\_speed} (open, $\mathrm{m/s}$).}
The same marked-object protocol is used, but the target is world-frame horizontal speed.
At each keyframe with a valid nuScenes \texttt{box\_velocity} we take $\sqrt{v_x^2+v_y^2}$ and average over the visible trajectory.
Objects without a valid velocity on enough keyframes are discarded.

\paragraph{\texttt{distance\_trend} (MCQ, A--E).}
We pair two co-visible tracks (dynamic--dynamic, dynamic--static, or dynamic--ego), mark each with a coloured cross, and form the global-frame centre distance series $d(t)=\|p_A(t)-p_B(t)\|$.
The series is classified into five templates: gradually closer, gradually farther, farther then closer, closer then farther, or approximately constant.
A pair is kept only if both entities remain co-visible over the clip.
The official 500-item split is stratified on pair type; surplus pairs are training-only.

\paragraph{\texttt{relative\_size} (MCQ, A--D).}
The clip is a concatenation of outdoor nuScenes shots, not one video that already contains four objects.
Four objects are marked with distinct colours, each taken from its own shot.
Ground truth is the 3D box volume $l\cdot w\cdot h$; the question asks which colour is largest.
The official split is a 500-item subset of a larger pool.

\paragraph{\texttt{relative\_speed} (MCQ).}
The clip is built the same way: outdoor nuScenes shots concatenated into one video, with four marked objects that do not co-occur in a single shot.
They are ranked by the same horizontal mean speed used for \texttt{absolute\_speed}.
The question asks which colour is fastest.

\paragraph{\texttt{object\_counting} (open count).}
No spatial cross is drawn: the model must enumerate the full field of view.
Each clip is paired with several questions over official nuScenes category$\times$attribute labels (e.g.\ moving / parked / stopped vehicles, moving pedestrians).
Counts are instance IDs that appear in the clip, not per-frame detections.
The official set is 100 clips / 406 questions.

\paragraph{\texttt{camera\_displacement} (MCQ).}
We take a 10-frame window with keyframe stride 2 (about $1\,\mathrm{s}$ between frames) and compute the horizontal path length of the recording camera in world coordinates---the sum of consecutive ego translations, not the net start-to-end displacement.
The correct option is the nearest rounded magnitude bin; distractors are other bins.
Windows with a missing ego pose are dropped.

\paragraph{\texttt{camera\_rotation} (MCQ).}
The same 10-frame, $1\,\mathrm{s}$-stride windows are used.
The target is the absolute magnitude of the camera yaw change from the first frame to the last; options are rounded degree bins.

\paragraph{\texttt{perspective\_matching} (MCQ; EgoLife).}
We construct viewpoint-QA from EgoLife sessions that contain six synchronized egocentric streams recorded by different participants~\citep{yang2025egolife}.
We identify the people appearing in each egocentric view and align those viewpoints in time.
Segments with at least three identified people become Clip~1; the synchronized egocentric video of one of those people is Clip~2.
The question asks which person in Clip~1 corresponds to the viewpoint of Clip~2, scoring cross-view identity association.

\paragraph{\texttt{egocentric\_contact} (MCQ; EgoExo4D).}
We construct contact QA from synchronized egocentric and exocentric EgoExo4D videos using the dataset's object-relation annotations~\citep{grauman2024egoexo4d}.
Suitable 15-second windows are selected from exocentric videos, each containing at least three visible objects with valid annotations.
The temporally aligned egocentric video supplies the ground-truth contact relations.
Contact is defined from the wearer's visual perspective: two objects are in contact if they appear to touch or occlude each other, regardless of whether they physically interact in 3D.
Retained samples are four-choice questions that require the model to infer, from the exocentric observation, which objects come into visual contact in the wearer's view.

\subsection{Human-review interface}
\label{sec:app_human_review}

\begin{figure}[h]
\centering
\includegraphics[width=\linewidth]{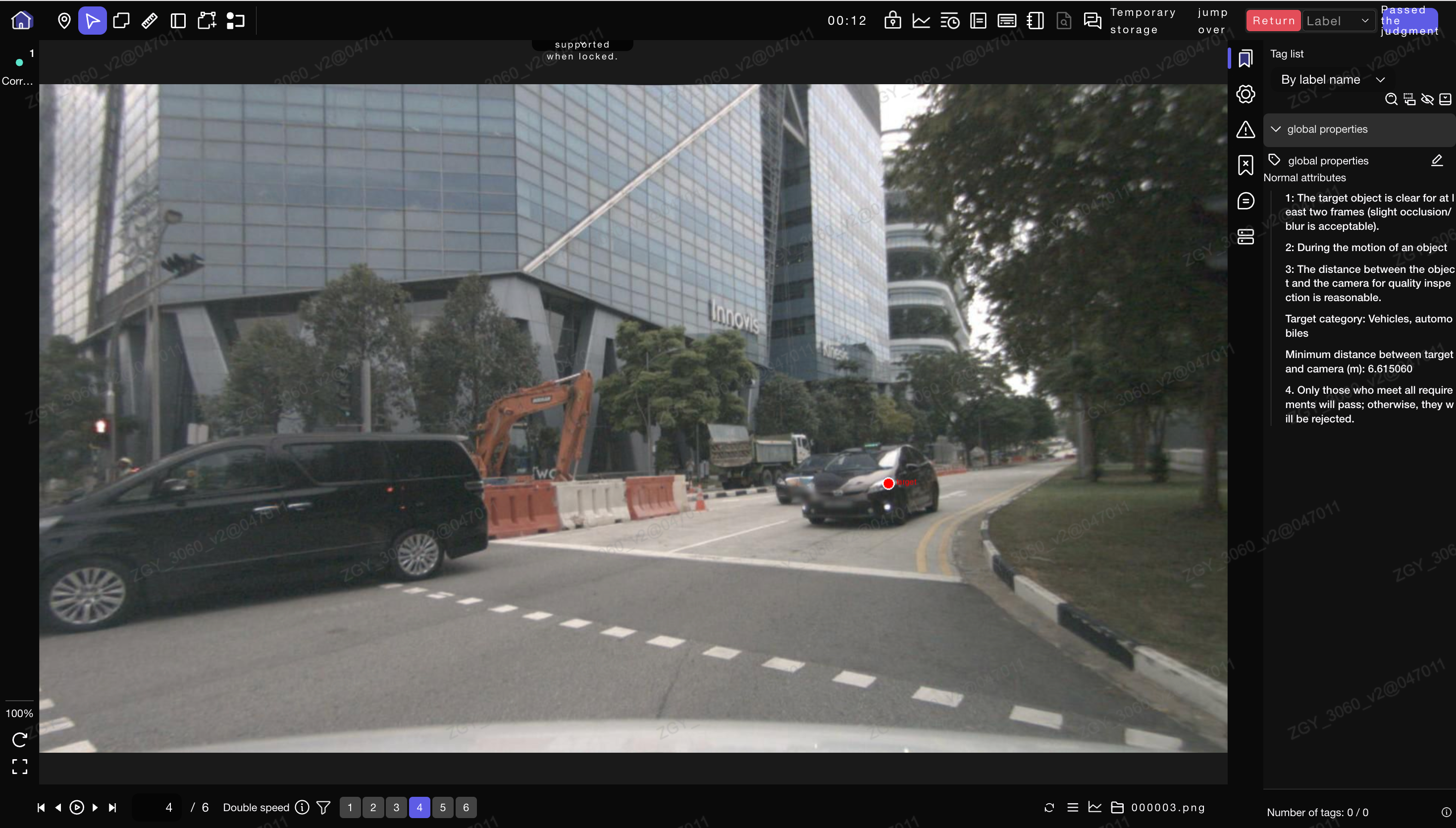}
\caption{\textbf{Dedicated inspection interface.}
The clip and the query marker are shown next to the written checks. The annotator passes or rejects the item from this view.}
\label{fig:human_review}
\end{figure}

The 12 annotators in Section~\ref{sec:data_pipeline} review every official-split item in a dedicated inspection system supplied by the data-annotation company.
Figure~\ref{fig:human_review} shows the interface: the clip plays with the query marker overlaid, and the written checks for that item---target clarity, whether the object's motion is consistent with the clip, and the metric distance to the camera---sit beside the video.
The annotator passes or rejects the item in this view.

\subsection{Semantic Tracking VQA construction}
\label{sec:app_tracking_vqa}

\begin{figure}[h]
\centering
\includegraphics[width=0.98\linewidth]{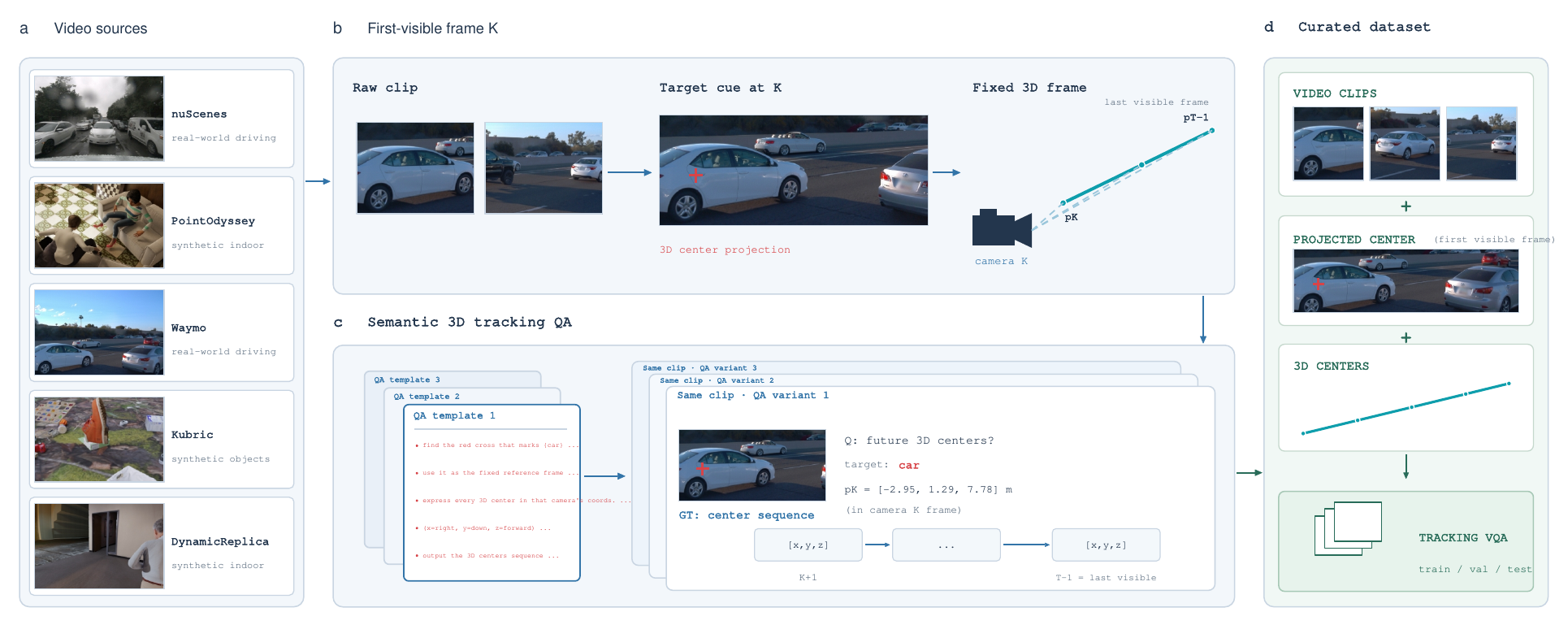}
\caption{\textbf{Semantic Tracking VQA construction.}
Source videos with native 3D tracks are filtered into a motion-aware pool, remade as mid-mark $T{=}20$ clips with a single red cross on frame $K$, then converted into VQA whose answer is a cam-locked metric trace (no start coordinate in the question).
The 15k mix mixes outdoor and indoor / synthetic tracks.}
\label{fig:tracking_vqa_pipeline}
\end{figure}

TAP Stage~B (Section~\ref{sec:method_tap}) is trained on a \emph{Semantic Tracking VQA} mix of 15{,}000 clips.
Unlike \textsc{T4D-Bench}, the supervised target is not a derived metre or letter, but an instance-centric 3D centre trajectory $\tau$ in a locked mark-frame camera, optionally prefixed by a short object name.
Figure~\ref{fig:tracking_vqa_pipeline} summarises the construction pipeline.

\paragraph{Sources.}
Table~\ref{tab:tracking_vqa_sources} lists the five source corpora.
Outdoor clips come from nuScenes~\citep{caesar2020nuscenes} mix-tracking instances and Waymo Open Dataset~\citep{sun2020waymo}; indoor / synthetic tracks come from PointOdyssey~\citep{zheng2023pointodyssey}, Kubric~\citep{greff2022kubric}, and Dynamic Replica~\citep{karaev2023dynamicstereo}.
Every clip is a single-camera, single-object span of $T{=}20$ frames with a metric 3D centre track and per-frame cameras.

\begin{table}[h]
\centering
\caption{\textbf{Semantic Tracking VQA 15k mix} (TAP Stage~B).}
\label{tab:tracking_vqa_sources}
\small
\setlength{\tabcolsep}{4pt}
\begin{tabular}{llrr}
\toprule
Source & Domain & Clips & Share \\
\midrule
PointOdyssey & indoor synthetic & 6{,}528 & 43.5\% \\
nuScenes & outdoor & 6{,}403 & 42.7\% \\
Kubric & synthetic & 1{,}000 & 6.7\% \\
Waymo & outdoor & 971 & 6.5\% \\
Dynamic Replica & indoor synthetic & 98 & 0.7\% \\
\midrule
Total & & \textbf{15{,}000} & 100\% \\
\bottomrule
\end{tabular}
\end{table}

\paragraph{Track pool.}
From each source we keep tracks that (i)~stay in front of the camera ($z{>}0$) with the projected centre inside the image, (ii)~use one camera channel for the whole clip, and (iii)~move enough that a freeze-frame cannot solve the task: path length or cam-plane max deviation at least $0.5\,\mathrm{m}$.
Category preference is vehicles, pedestrians, and cyclists for the outdoor clips; PointOdyssey / Kubric keep their native object labels for the optional semantic prefix.

\paragraph{Mid-mark window.}
Given a $T{=}20$ track we sample a mark index $K\sim\mathrm{Uniform}\{0,\ldots,15\}$ with $K\le T{-}5$ so that at least five future frames remain.
We rebuild the clip so that the red cross sits at \emph{local} frame $K$ (often interior: mid-mark): frames before $K$ are unmarked context; frames after $K$ continue the same physical track.
Only frame $K$ receives the cross, drawn on the projected 3D centre with an adaptive arm length; all other frames stay raw RGB.

\paragraph{Cam-locked answer.}
The reference frame is the camera at $K$ (right--down--forward, metres), not the moving ego camera of later frames.
The ground-truth answer is
\[
  \tau=\bigl[(x_K,y_K,z_K),\ldots,(x_{T-1},y_{T-1},z_{T-1})\bigr]
\]
in that locked frame, optionally prefixed by a short category string (e.g.\ ``car'', ``pedestrian'').
The question never reveals a start coordinate $P_0$: the model must bind the cross to appearance and read the track from SpatialTrackerV2 tokens---the same constraint used at \textsc{T4D-Bench} test time.

\paragraph{Filtering and packaging.}
After the camMark transform we drop clips whose answer path is nearly static in the mark camera (path length ${<}0.5\,\mathrm{m}$), even if the world-frame track moved.
Instances are stored as VQA folders (ordered RGB frames, camera meta, $\tau$) and indexed by a 15k SpaTrack-offline training manifest consumed by TAP Stage~B.

\subsection{Clip statistics}
\label{sec:app_bench_stats}

\begin{figure*}[t]
\centering
\includegraphics[width=0.98\linewidth]{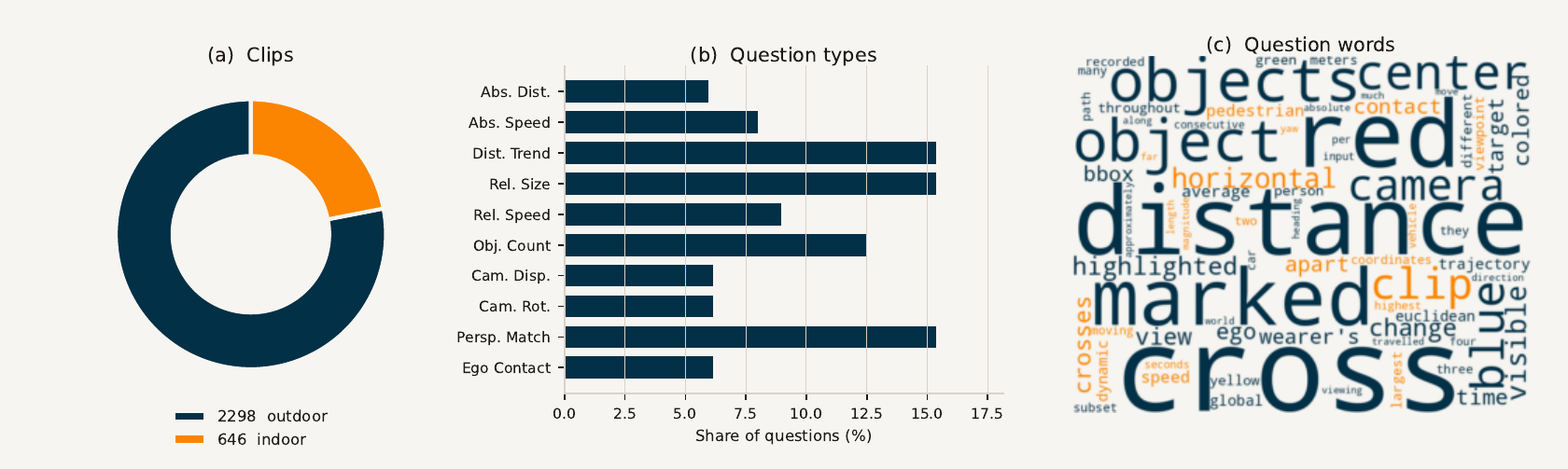}
\caption{\textbf{Statistics of \textsc{T4D-Bench}.}
(a) Outdoor and indoor clips under the setting in Section~\ref{sec:bench_contrast}: nuScenes outdoor, EgoLife indoor, EgoExo4D cycling outdoor and cooking indoor (2{,}298 / 646).
(b) Share of the 3{,}250 questions by task.
(c) Words in the question stems.}
\label{fig:bench_profile}
\end{figure*}

\begin{figure}[h]
\centering
\includegraphics[width=0.92\linewidth]{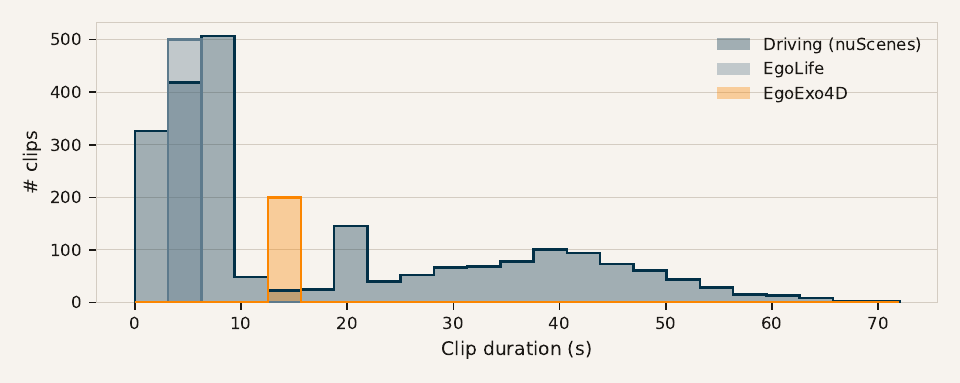}
\caption{\textbf{Clip-duration distribution} on the official split, grouped by video source.
Most outdoor items are short tracked spans; \texttt{relative\_size} / \texttt{relative\_speed} form the long tail.
EgoLife is a 5\,s packed pair; EgoExo4D is a 15\,s window.}
\label{fig:bench_stats}
\end{figure}

Table~\ref{tab:bench_stats} and Figure~\ref{fig:bench_stats} summarise clip length on the official split.
Questions are instantiated from a small template set (object names and numeric bins vary).
Question wording is summarised by the stem cloud in Figure~\ref{fig:bench_profile}; the table below reports clip geometry.

Frame counts are the on-disk clip lengths.
Evaluation samples at most 128 frames: a few \texttt{relative\_\allowbreak{}size} and \texttt{relative\_\allowbreak{}speed} clips exceed that (max 145 and 129 frames) and are truncated at test time.
\texttt{object\_counting} is the only task with several questions per clip (406 QA on 100 videos).
Outdoor duration uses nuScenes keyframe timestamps ($\approx 0.5\,\mathrm{s}$, or $\approx 1\,\mathrm{s}$ for the 10-frame camera windows).
EgoLife clips are 5\,s packed into 16 frames; EgoExo4D uses 15\,s source windows packed into 16 evaluation frames.

\begin{table}[h]
\centering
\caption{\textbf{Official-split clip statistics,} one row per task.
Frames are on-disk lengths (eval $\leq$128).
Duration is the physical span of the clip.
Min / mean / max are over clips, except QA which is a count.
The 200 \texttt{egocentric\_contact} clips are 54 outdoor cycling and 146 indoor cooking; setting totals are in Section~\ref{sec:bench_contrast}.}
\label{tab:bench_stats}
\small
\setlength{\tabcolsep}{3.2pt}
\begin{tabular}{lrrcc}
\toprule
Task & Clips & QA & Frames (min / mean / max) & Duration, s (min / mean / max) \\
\midrule
\texttt{absolute\_distance} & 193 & 193 & 4 / 13.5 / 40 & 1.4 / 6.8 / 19.4 \\
\texttt{absolute\_speed} & 260 & 260 & 4 / 10.7 / 41 & 1.5 / 4.8 / 20.0 \\
\texttt{distance\_trend} & 500 & 500 & 5 / 9.7 / 39 & 2.0 / 4.3 / 19.0 \\
\texttt{relative\_size} & 500 & 500 & 30 / 82.5 / 145 & 14.5 / 40.7 / 72.0 \\
\texttt{relative\_speed} & 291 & 291 & 27 / 72.8 / 129 & 13.0 / 35.9 / 64.0 \\
\texttt{object\_counting} & 100 & 406 & 39 / 40.1 / 41 & 19.0 / 19.5 / 20.0 \\
\texttt{camera\_displacement} & 200 & 200 & 10 / 10.0 / 10 & 8.7 / 9.0 / 9.2 \\
\texttt{camera\_rotation} & 200 & 200 & 10 / 10.0 / 10 & 8.6 / 9.0 / 9.2 \\
\texttt{perspective\_matching} & 500 & 500 & 16 / 16.0 / 16 & 5.0 / 5.0 / 5.0 \\
\texttt{egocentric\_contact} & 200 & 200 & 16 / 16.0 / 16 & 15.0 / 15.0 / 15.0 \\
\midrule
All & 2{,}944 & 3{,}250 & 4 / 31.2 / 145 & 1.4 / 15.8 / 72.0 \\
\bottomrule
\end{tabular}
\end{table}

\clearpage
\subsection{VSI-Bench}
\label{sec:app_vsi}

To examine performance beyond \textsc{T4D-Bench}, we also evaluate \textsc{T4D} on VSI-Bench~\citep{yang2024thinking}, an external benchmark for static egocentric spatial understanding.
VSI-Bench complements our dynamic evaluation with eight tasks covering object count, distance, size, room size, direction, route planning, and appearance order.
As shown in Table~\ref{tab:vsi}, \textsc{T4D} (4B) obtains an Avg. of 69.38, 8.5 points above the strongest listed baseline, VLM-3R (7B, 60.9).
This result provides cross-benchmark evidence of strong spatial understanding, while VSI-Bench does not directly test dynamic 4D reasoning.
For transparency, baseline scores are taken from the published results on the same tasks~\citep{fan2025vlm3r}; we did not rerun them under our resolution or evaluation setup.

\begin{table}[H]
\centering
\caption{\textbf{VSI-Bench results} (\%).
Numeric tasks use mean relative accuracy; multiple-choice tasks use exact match. Avg. is the unweighted mean.
Baselines are from \citet{fan2025vlm3r} and were not rerun under our setup. Bold marks the best score in each column.}
\label{tab:vsi}
\small
\setlength{\tabcolsep}{3.2pt}
\begin{tabular}{lccccccccc}
\toprule
Model & \shortstack{Obj.\\Count} & \shortstack{Abs.\\Dist.} & \shortstack{Obj.\\Size} & \shortstack{Room\\Size} & \shortstack{Rel.\\Dist.} & \shortstack{Rel.\\Dir.} & \shortstack{Route\\Plan} & \shortstack{Appr.\\Order} & Avg. \\
\midrule
Spatial-MLLM-4B~\citep{wu2025spatialmllm} & 65.3 & 34.8 & 63.1 & 45.1 & 41.3 & 46.2 & 33.5 & 46.3 & 47.0 \\
VG-LLM-4B~\citep{zheng2025vgllm} & 66.0 & 37.8 & 55.2 & 59.2 & 44.6 & 45.6 & 33.5 & 36.4 & 47.3 \\
VLM-3R-7B~\citep{fan2025vlm3r} & 70.2 & 49.4 & 69.2 & 67.1 & 65.4 & 80.5 & \textbf{45.4} & 40.1 & 60.9 \\
\textbf{T4D (4B)} & \textbf{72.04} & \textbf{55.72} & \textbf{75.63} & \textbf{72.36} & \textbf{69.15} & \textbf{82.98} & 44.33 & \textbf{82.85} & \textbf{69.38} \\
\bottomrule
\end{tabular}
\end{table}

\end{document}